\documentclass[letterpaper]{article} 
\usepackage{aaai2027}  
\usepackage[hyphens]{url}  
\usepackage{graphicx} 
\usepackage{natbib}  
\usepackage{caption} 
\usepackage{algorithm}
\usepackage{algorithmic}
\usepackage{amsmath}
\usepackage{amssymb}

\usepackage{booktabs}
\usepackage{multirow}
\usepackage{graphicx}

\usepackage[table]{xcolor}
\newcommand{\resultrow}{\rowcolor{blue!8}\cellcolor{white}}
\definecolor{lightgray}{gray}{0.93}
\definecolor{lightgray}{HTML}{E6F0FA}
\usepackage{newfloat}
\usepackage{listings}
\DeclareCaptionStyle{ruled}{labelfont=normalfont,labelsep=colon,strut=off} 
\floatstyle{ruled}
\newfloat{listing}{tb}{lst}{}
\floatname{listing}{Listing}

\usepackage{booktabs}

\title{Uni-Nutri: A Unified Framework for Food Nutrition Estimation with Arbitrary RGB-Anchored Modality Combinations}

\author{
    Dongjian Yu\textsuperscript{\rm 1},
    Weiqing Min \textsuperscript{\rm 2,3},
    Xin Jin \textsuperscript{\rm 4},
    Qian Jiang \textsuperscript{\rm 4},
    Shuqiang Jiang \textsuperscript{\rm 2,3},
    Yan Wang \textsuperscript{\rm 1}\corresponding
}

\affiliations{
    \textsuperscript{\rm 1}College of Computer Science, Sichuan University, China \\
    \textsuperscript{\rm 2}State Key Laboratory of AI Safety, Institute of Computing Technology, Chinese Academy of Sciences, China \\
    \textsuperscript{\rm 3}University of Chinese Academy of Sciences, China \\
    \textsuperscript{\rm 4}School of Software, Yunnan University, China   

}

\begin{document}

\maketitle

\begin{abstract}

Food nutrition estimation plays an important role in health management, dietary monitoring, and intelligent healthcare. 
Existing methods are typically designed for fixed input configurations, such as RGB, RGB-D, or RGB-D with ingredient information.
However, not all modalities are available in real-world applications, and supporting different input configurations often requires separate models, leading to increased training and storage costs.
To address this limitation, we propose Uni-Nutri, a unified framework for food nutrition estimation that handles arbitrary RGB-anchored modality combinations within a single model.
Specifically, we introduce a complementarity-aware multimodal fusion that flexibly integrates available modalities while accounting for heterogeneous modality absence.
We further propose Optimal Transport (OT)-guided depth proxy learning to recover missing geometric cues, while recoverability-aware ingredient semantic completion selectively recovers ingredient semantics supported by visual evidence.
To better exploit the interaction between visual content and available ingredient information, we design visual-guided ingredient reasoning that identifies and emphasizes visually consistent ingredient semantics.
Finally, we introduce progressive full-to-partial modality learning, transferring knowledge from complete observations to partial modality settings and improving robustness to missing modalities while preserving full-modality performance.
Extensive experiments on multiple food nutrition estimation datasets demonstrate the effectiveness and robustness of Uni-Nutri under varying modality availability.
Our code is available at \url{https://github.com/yudongjian/Uni-Nutri}.

\end{abstract}


\section{Introduction}

Food nutrition estimation plays an important role in health management, dietary monitoring, chronic disease intervention, and intelligent healthcare \cite{min2019survey, 10144465}. 
Accurately estimating nutritional attributes such as calories, mass, fat, carbohydrates, and protein can support personalized diet analysis, nutrition intake monitoring, and long-term health management \cite{chotwanvirat2024advancements, qi2025advancing}. 
Traditional nutrition assessment methods usually rely on manual recording, dietary recall, food weighing, and expert analysis. 
These procedures are often tedious and labor-intensive, and they can be affected by subjective judgment and memory bias \cite{dao2019dietary, subhi2019vision, wang2022review, riaz2026advances, wang2026multimodal}.

\begin{figure}[]
    \centerline{\includegraphics[width=0.95\linewidth]{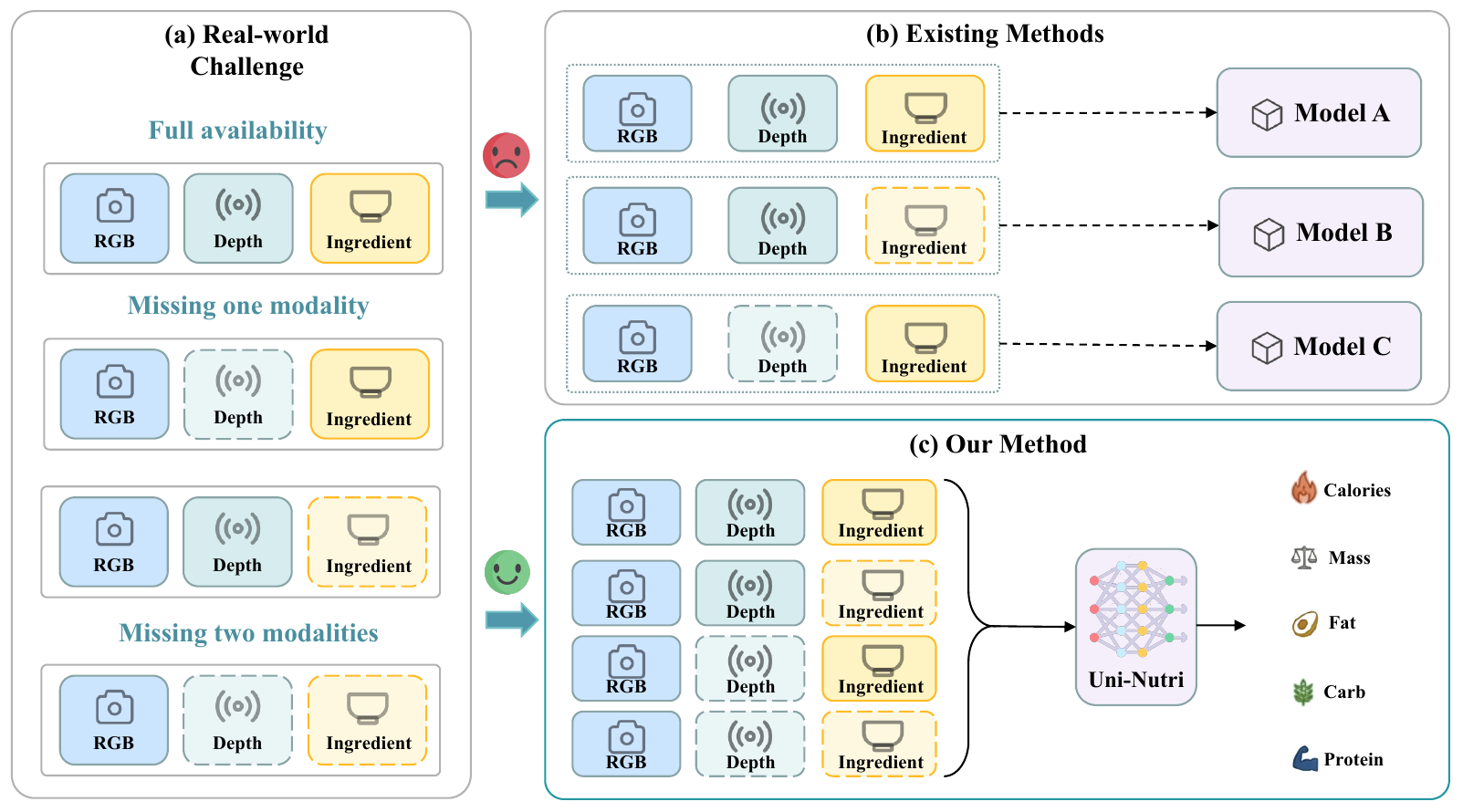}}
\caption{Illustration of the gap between varying modality availability in real-world scenarios and existing methods restricted to fixed modality configurations, and how Uni-Nutri bridges this gap through unified nutrition estimation.}

    \label{image_1}
\end{figure}

Recent advances in artificial intelligence and computer vision have significantly promoted AI-based food nutrition estimation \cite{lo2020image, salinari2023application, 10.1145/3715143, wei2025scnns, dhaliwal2025nutribench}.
Existing studies typically utilize food images and further incorporate auxiliary modalities, such as depth and ingredient information, to improve prediction accuracy \cite{foods11213429, shao2023end}. 
Some methods rely solely on RGB images, offering convenient data acquisition while achieving competitive nutrition prediction performance \cite{foods11213429, ma2024mfp3d, yu2026omnifood8k}. Other methods further incorporate depth information or combine RGB-D inputs with ingredient information, providing richer visual, geometric, and semantic cues for more accurate nutrient estimation \cite{he2020multi, foods12234293, zhao2024visual}. Collectively, these studies have demonstrated the effectiveness of both visual and multimodal information for accurate food nutrition estimation.


In real-world scenarios, not all modalities can be simultaneously acquired due to limitations in data acquisition devices and domain knowledge.
Consequently, different users and applications may provide different input configurations, as illustrated in Fig.~\ref{image_1}(a). In contrast, existing food nutrition estimation methods are typically developed for fixed modality configurations, as shown in Fig.~\ref{image_1}(b). Supporting varying configurations therefore requires training and maintaining multiple configuration-specific models, increasing training and storage costs and limiting scalability.
To overcome this limitation, we seek to design a unified food nutrition estimation framework that can flexibly handle varying modality configurations within a single model, as illustrated in Fig.~\ref{image_1}(c).
Despite its clear practical value, unified nutrition estimation under varying modality availability remains challenging. 
First, maintaining robust and reliable predictions when auxiliary modalities are unavailable is non-trivial. 
Second, effectively integrating heterogeneous inputs across different modality configurations remains difficult. 
Third, transferring knowledge from complete observations to partial-modality settings without compromising full-modality performance poses an additional challenge.

To address these challenges, we propose Uni-Nutri, a unified framework for food nutrition estimation under varying RGB-anchored modality availability. Uni-Nutri uses a single model to jointly predict multiple nutritional attributes from RGB with optional depth and ingredient information.
Specifically, we first introduce Complementarity-aware Multimodal Fusion to uniformly model and fuse diverse modality configurations, including both complete and incomplete modality settings. When ingredient information is available, we further propose Visual-Guided Ingredient Reasoning (VGIR) to identify informative ingredient cues and enhance nutrition estimation with fine-grained semantic evidence.
For missing modalities, we handle different missing patterns according to their information characteristics. 
For missing depth, an Optimal Transport-guided Depth Proxy (OTDP) Learning mechanism aligns generated proxy representations with real depth features through optimal transport, enabling geometric knowledge transfer.
For missing ingredient information, Recoverability-Aware Ingredient Semantic Completion (RISC) is introduced to selectively recover ingredient-related semantic representations from available modalities.
Finally, we propose Progressive Full-to-Partial Learning (PFTP), which uses full-modality representations to guide partial-modality learning, improving robustness to modality absence while preserving full-modality performance.
The main contributions of this work can be summarized as follows:


\begin{itemize}
    
    \item To handle varying modality availability in real-world scenarios, we propose Uni-Nutri, a unified RGB-anchored framework for food nutrition estimation. It enables nutrition prediction across diverse modality configurations.
    
    \item We introduce complementarity-aware multimodal fusion to uniformly model complete and incomplete modality configurations. It integrates VGIR to refine ingredient evidence, and OTDP and RISC to recover missing geometric and ingredient semantics information, respectively.

    \item We propose Progressive Full-to-Partial Modality Learning to improve robustness to modality absence while preserving full-modality performance.
    Experiments on three datasets demonstrate Uni-Nutri’s effectiveness.

\end{itemize}

\section{Related Work}

\subsection{Image-based Food Nutrition Estimation}
Recent advances in artificial intelligence and computer vision have promoted automated food nutrition estimation \cite{foods12234293, zhao2024visual, yu2026omnifood8k, 11553837, 10.1145/3746027.3754588}. Deepak et al. \cite{nr2022framework} developed a CNN-based framework for food recognition and nutritional value prediction. Swin-Nutrition \cite{foods11213429} further adopted the Swin Transformer to enhance visual feature modeling, achieving promising nutrition prediction performance.
Konstantakopoulos et al. \cite{10144465} estimated food weight using boosting algorithms based on visual features such as color, shape, and texture, providing useful portion cues for nutrition estimation.
He et al. \cite{he2020multi} proposed an RGB image-based multi-task dietary assessment framework that jointly performs food recognition and portion size estimation.
Wang et al. \cite{10246427} proposed Coarse-to-Fine method, which progressively refines nutrition estimation from coarse visual representations to fine-grained prediction.
Shao et al. \cite{shao2023end} estimated food portions by reconstructing food shape from a monocular image, highlighting the importance of geometric cues in image-based dietary assessment.
Wang et al. \cite{wang2024nutritional} proposed a Swin Transformer-based approach for nutritional composition analysis from food images, further demonstrating the effectiveness of Transformer architectures in image-based nutrition estimation.

\begin{figure*}[]
    \centerline{\includegraphics[width=0.98\linewidth]{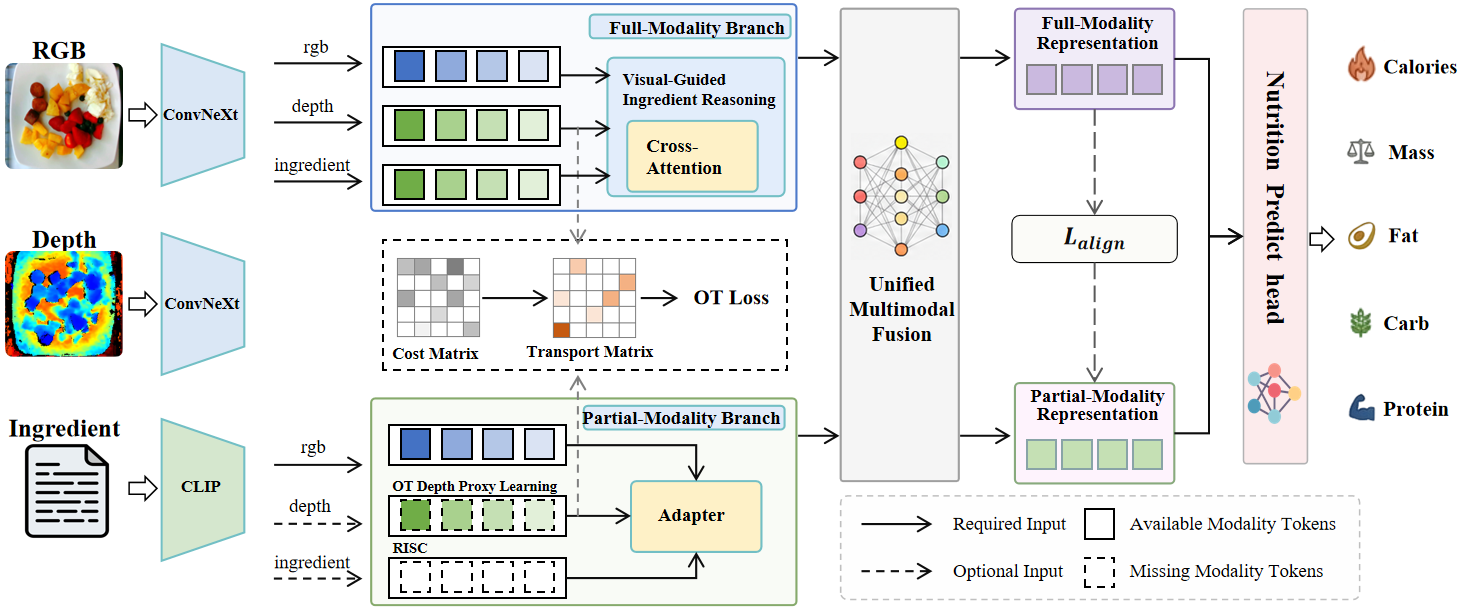}}
\caption{Overall architecture of the proposed Uni-Nutri framework under diverse modality configurations.}
    \label{image_AI}
\end{figure*}

\subsection{Multimodal Food Nutrition Estimation}

Recent studies have incorporated depth and ingredient information to improve food nutrition estimation \cite{SHAO2023136309, 10774071, 10.1145/3746027.3755750, wu2025dual}.
Nutrition5K~\cite{thames2021nutrition5k} established a benchmark and evaluated both RGB and RGB-D baselines, demonstrating the value of depth cues for nutrition prediction.
Vinod et al.~\cite{9874714} incorporated depth information into energy density estimation, while RGB-D Net~\cite{SHAO2023136309} jointly modeled appearance and geometric information through multimodal fusion.
Ma et al.~\cite{ma2025food} further enhanced RGB-D representations using a dedicated fusion module and a bidirectional feature pyramid network.
Ingredient-guided methods further exploit semantic composition information.
Feng et al.~\cite{10774071} and IGSMNet~\cite{foods14213697} used ingredient semantics to guide interactions between RGB and depth features.
DSDGF-Nutri~\cite{hou2025dsdgf} further introduced ingredient guidance and nutrient-specific prompts to construct task-aware representations for different nutritional targets.
Despite the effectiveness of multimodal information, most existing methods are designed for fixed modality configurations and rely on users to provide all predefined modalities.

\section{Problem Definition}

Given a food sample with multiple possible input modalities, including RGB image, depth image, and ingredient information, the goal of food nutrition estimation is to predict multiple nutritional attributes.
Although these three modalities can theoretically form seven non-empty subsets, not all combinations are practically meaningful for food nutrition estimation. In this work, we treat RGB as the anchor modality because RGB images provide essential semantic cues for identifying food categories and distinguishing different food regions. In contrast, depth-only input cannot determine food categories, while ingredient-only input is underdetermined without ingredient weights or portion sizes. Moreover, without RGB images, even the combination of depth and ingredient information lacks explicit correspondence between ingredient items and spatial food regions. \textbf{Therefore}, we focus on four practically valid RGB-anchored modality settings: RGB, RGB-D, RGB-Ingredient, and RGB-D-Ingredient.
Formally, let $\mathcal{M}=\{R,D,I\}$ denote RGB, depth, and ingredient modalities, respectively. We consider four RGB-anchored modality configurations:
\begin{equation}
\Omega=\{\{R\},\{R,D\},\{R,I\},\{R,D,I\}\},
\label{eq_1}
\end{equation}
where $\mathcal{S}\in\Omega$ denotes the available modality configuration.

\section{Method}

\subsection{Overview}

We propose Uni-Nutri, a unified framework for food nutrition estimation under varying modality availability, as shown in Fig.~\ref{image_AI}. 
Specifically, given a modality configuration S, the model takes the multimodal inputs defined in Eq. \ref{eq_1} and predicts the corresponding nutritional values.
Uni-Nutri first employs ConvNeXt-based visual encoders and a CLIP text encoder to extract visual and ingredient representations, respectively.
We then introduce Complementarity-aware Multimodal Fusion to capture the complementary relationships among appearance, geometry, and ingredient semantics. Furthermore, we propose Progressive Full-to-Partial Learning, which progressively leverages full-modality representations to guide the learning of different partial-modality configurations, thereby balancing full-modality performance and robustness to modality absence.

\subsection{Modality Representation Learning}

\noindent\textbf{Visual Feature Extraction. }
For each available visual modality $m \in \{\mathrm{rgb}, \mathrm{depth}\} \cap S$, we employ a modality-specific ConvNeXt encoder $E_{\mathrm{vis}}^{m}$ to extract its representation as $h_i^{m}=E_{\mathrm{vis}}^{m}(x_i^{m})$, where the RGB and depth encoders capture appearance and geometric cues, respectively.

\noindent\textbf{Ingredient Semantic Encoding.}
To preserve the fine-grained semantics of individual ingredients, we introduce a per-ingredient semantic encoding mechanism. Instead of directly compressing the whole ingredient list into a single representation, we encode each ingredient as an independent semantic token. Specifically, a food-related text prompt is first constructed for each ingredient, and a frozen CLIP text encoder is used to extract its semantic feature.
A trainable adapter projects each frozen CLIP ingredient feature into
the shared representation space:
\begin{equation}
q_{i,j}
=
P_{\mathrm{ing}}
\left(
E_{\mathrm{CLIP}}(c_{i,j})
\right),
\end{equation}
where $c_{i,j}$ denotes the $j$-th ingredient of the $i$-th sample,
$E_{\mathrm{CLIP}}(\cdot)$ is the frozen CLIP text encoder, and
$P_{\mathrm{ing}}(\cdot)$ is a trainable adapter. This preserves
ingredient-level semantics for subsequent reasoning and fusion.
This design preserves the semantic identity of each ingredient and delays feature aggregation to the subsequent reasoning stage, providing fine-grained semantic cues for ingredient reasoning and multimodal fusion.

\subsection{Complementarity-aware Multimodal Fusion}

RGB, Depth, and Ingredient describe food from complementary perspectives. RGB mainly captures visual appearance, Depth provides geometric structure, and Ingredient conveys high-level composition semantics. However, the availability of Depth and Ingredient varies across different input configurations. Treating all configurations with a fixed fusion strategy may fail to sufficiently exploit observed information and appropriately handle modality absence. To address this issue, we propose Complementarity-aware Multimodal Fusion, which explicitly distinguishes available and missing modalities. Observed modalities are directly exploited for cross-modal interaction, whereas absent modalities are handled according to their distinct information characteristics.

\subsubsection{Available Modality Modeling.}
When Depth is available, we directly exploit its observed geometric representation. Specifically, the high-level Depth feature map is projected into a set of local Depth Tokens
$D_i=\{d_{i,n}\}_{n=1}^{N_d}$.
Together with RGB Tokens $R_i$, they form the visual token set:
\begin{equation}
V_i=[R_i;D_i],
\end{equation}
which jointly preserves appearance and geometric information for subsequent multimodal reasoning.

\textbf{\textit{Visual-Guided Ingredient Reasoning (VGIR).}}
When Ingredient information is available, simply averaging Ingredient Tokens may obscure the distinct roles of individual ingredients in nutrition estimation. We therefore introduce a visual-guided ingredient reasoning mechanism. Given the ingredient token set
$Q_i=\{q_{i,j}\}_{j=1}^{N_i}$,
each ingredient token queries the visual token set to retrieve ingredient-related visual evidence:
\begin{equation}
e_{i,j}^{v}
=
\operatorname{MHA}
\left(
q_{i,j},V_i,V_i
\right),
\end{equation}
where $e_{i,j}^{v}$ denotes the visual evidence associated with the $j$-th ingredient, $\operatorname{MHA}(\cdot)$ denotes multi-head attention.

Since different ingredients contribute unequally to the nutritional representation of a food, we jointly consider the individual ingredient representation $q_{i,j}$, global ingredient context $\bar q_i$, and global visual representation $v_i$ to estimate ingredient contribution:
\begin{equation}
\begin{aligned}
s_{i,j}
&=
f_{\mathrm{rel}}
\left(
[q_{i,j};\bar q_i;v_i]
\right), \\
\alpha_{i,j}
&=
\operatorname{Softmax}_{j}
\left(
s_{i,j}/\tau_r
\right).
\end{aligned}
\end{equation}
where $\alpha_{i,j}$ denotes the relative contribution of the $j$-th ingredient.
In addition to visually retrieved evidence, ingredient semantics and global food context may provide complementary cues. We therefore construct contextual evidence as:
\begin{equation}
e_{i,j}^{c}
=
f_{\mathrm{ctx}}
\left(
[q_{i,j};\bar q_i;v_i]
\right).
\end{equation}
An adaptive evidence gate is employed to balance visual and contextual evidence:
\begin{equation}
[\beta_{i,j}^{v},\beta_{i,j}^{c}]
=
\operatorname{Softmax}
\left(
f_{\mathrm{gate}}
[
q_{i,j};
e_{i,j}^{v};
e_{i,j}^{c}
]
\right),
\end{equation}
and the ingredient-specific evidence is obtained as:
\begin{equation}
e_{i,j}
=
\beta_{i,j}^{v}e_{i,j}^{v}
+
\beta_{i,j}^{c}e_{i,j}^{c}.
\end{equation}
Finally, the ingredient-guided representation is aggregated according to the learned contribution weights:
\begin{equation}
z_i^{\mathrm{ing}}
=
\sum_{j=1}^{N_i}
\alpha_{i,j}e_{i,j}.
\end{equation}
Thus, Uni-Nutri dynamically emphasizes informative ingredients by jointly considering ingredient semantics and observed food content, rather than assigning uniform importance to all ingredients.

\subsubsection{Missing Modality Modeling.}
Depth and Ingredient exhibit substantially different information characteristics. Depth represents continuous geometric structure, whereas Ingredient provides discrete high-level composition semantics. We therefore avoid applying a homogeneous completion strategy to different missing modalities and instead adopt modality-specific handling.


\textbf{\textit{OT-Guided Depth Proxy Learning (OTDP).}}
Rather than simply removing the depth branch when Depth is unavailable, we generate Depth Proxy Tokens to preserve useful geometric cues. For a depth-missing modality subset, the available tokens are constructed as:
\begin{equation}
A_i^{\mathcal S}
=
\begin{cases}
R_i, & \mathcal S=\{R\},\\
[R_i;Q_i], & \mathcal S=\{R,I\},
\end{cases}
\end{equation}
where $R_i$ and $Q_i$ denote the RGB and Ingredient Tokens, respectively. A set of learnable depth queries $U_d$ attends to the available tokens to generate the missing Depth representation:
\begin{equation}
\widetilde D_i
=
\operatorname{MHA}
\left(
U_d,
A_i^{\mathcal S},
A_i^{\mathcal S}
\right),
\end{equation}
where $\widetilde D_i$ denotes the generated Depth Proxy Tokens.

Cross-attention alone, however, does not explicitly ensure that the generated proxy preserves the local geometric patterns encoded by real Depth features. Instead of enforcing rigid position-wise reconstruction, we formulate proxy learning as distribution-level geometric transfer. During training, real Depth Tokens $D_i$ from the full-modality branch are used as fixed geometric targets.
We first construct a pairwise cost matrix between the generated and real Depth Tokens:
\begin{equation}
C_i
=
1-
\operatorname{Cos}
\left(
\widetilde D_i,
D_i
\right),
\end{equation}
where each entry of $C_i$ measures the cosine distance between a proxy token and a real Depth Token. The real Depth Tokens are detached during this process to provide a stable supervision target.

Based on this cost matrix, OT estimates an optimal transport plan $P_i^{*}$, which represents the soft correspondence between the two token sets:
\begin{equation}
P_i^{*}
=
\arg\min_{P\in\mathcal U}
\left\langle
P,C_i
\right\rangle
-
\varepsilon H(P),
\end{equation}
where $\mathcal U$ denotes the set of valid transport plans with uniform token weights, $H(P)$ is the entropy regularization term, and $\varepsilon$ controls its strength. We employ Sinkhorn iterations to efficiently obtain $P_i^{*}$.
The OT guidance loss is defined as:
\begin{equation}
\mathcal L_{\mathrm{OT}}
=
\frac{1}{B}
\sum_{i=1}^{B}
\left\langle
P_i^{*},C_i
\right\rangle .
\end{equation}
By minimizing the transport-weighted matching cost, the generated proxy learns local geometric patterns from real Depth observations without requiring one-to-one or position-wise token alignment. The OT guidance is used only during training, while inference requires only the observed modalities and the depth proxy generator.

\textit{\textbf{Recoverability-Aware Ingredient Semantic Completion (RISC).}}
Some ingredients, such as oil and seasonings, cannot be
reliably inferred from visual observations. Therefore, when
Ingredient is unavailable, we recover only visually supported
ingredient semantics rather than reconstructing the complete
ingredient list.
For $I\notin S$, we construct a query
$u_i=f_q(\operatorname{Pool}(X_i^S))$, where $X_i^S=R_i$
for $S=\{R\}$ and $X_i^S=[R_i;D_i]$ for $S=\{R,D\}$.
The query retrieves and aggregates the top-$K$ ingredient
prototypes:
\begin{equation}
z_i^{\mathrm{ret}}
=
\sum_{k\in\mathcal K_i}\pi_{i,k}b_k,
\quad
\pi_{i,k}
=
\operatorname{Softmax}_{k\in\mathcal K_i}
\left(
\frac{\operatorname{Cos}(u_i,b_k)}{\tau}
\right),
\end{equation}
where $b_k$ is a prototype constructed from training
ingredients, and $\mathcal K_i$ denotes the retrieved top-$K$
prototype indices.

We define ingredient recoverability as
$c_{i,j}=[1+\operatorname{Cos}(q_{i,j},e_{i,j}^{v})]/2$
and construct a teacher representation from the
Ingredient-available branch:
\begin{equation}
z_i^{\mathrm{tea}}
=
\sum_{j=1}^{N_i}\omega_{i,j}q_{i,j},
\qquad
\omega_{i,j}
=
\frac{
\alpha_{i,j}c_{i,j}
}{
\sum_{l=1}^{N_i}\alpha_{i,l}c_{i,l}+\epsilon
}.
\end{equation}

The recovery confidence is predicted as
$\rho_i=\sigma(f_{\mathrm{conf}}([u_i;z_i^{\mathrm{ret}}]))$,
with the teacher target
$\rho_i^{\mathrm{tea}}
=(\sum_j\alpha_{i,j}c_{i,j})
[1+\operatorname{Cos}(z_i^{\mathrm{ret}},
\operatorname{sg}(z_i^{\mathrm{tea}}))]/2$.
It balances the retrieved semantics and a learnable unknown
representation:
\begin{equation}
\widetilde z_i^{\mathrm{ing}}
=
\operatorname{LN}
\left(
\rho_i z_i^{\mathrm{ret}}
+
(1-\rho_i)z^{\mathrm{unk}}
\right).
\end{equation}
We supervise semantic recovery and confidence calibration:
\begin{align}
\mathcal L_{\mathrm{sem}}
&=
\frac{1}{2}
\Big[
1-\operatorname{Cos}
\left(
z_i^{\mathrm{ret}},
\operatorname{sg}(z_i^{\mathrm{tea}})
\right)
\nonumber\\
&\qquad+
1-\operatorname{Cos}
\left(
\widetilde z_i^{\mathrm{ing}},
\operatorname{sg}(z_i^{\mathrm{tea}})
\right)
\Big],
\nonumber\\
\mathcal L_{\mathrm{conf}}
&=
\operatorname{SmoothL1}
\left(
\rho_i,
\operatorname{sg}(\rho_i^{\mathrm{tea}})
\right),
\nonumber\\
\mathcal L_{\mathrm{RISC}}
&=
\lambda_{\mathrm{sem}}\mathcal L_{\mathrm{sem}}
+
\lambda_{\mathrm{conf}}\mathcal L_{\mathrm{conf}}.
\end{align}
The losses are averaged over the mini-batch.

\subsubsection{Modality-Aware Unified Fusion.}
After available-modality modeling and missing-modality recovery, the four
input configurations are represented in a unified form consisting of RGB,
Depth, and Ingredient features. Since observed and recovered features may
have different reliability, we explicitly encode the availability of the
original input modalities:
\begin{equation}
c_i^{\mathcal S}
=
\left[
1,\,
\mathbb{I}(D\in\mathcal S),\,
\mathbb{I}(I\in\mathcal S)
\right],
\qquad
m_i^{\mathcal S}
=
f_m(c_i^{\mathcal S}),
\end{equation}
where $m_i^{\mathcal S}$ denotes the embedding of the current modality
configuration. We then concatenate the global RGB representation, Depth
representation, ingredient-guided representation, and modality embedding,
and feed them into a shared fusion network:
\begin{equation}
z_i^{\mathcal S}
=
F_{\mathrm{fuse}}
\left(
[\bar r_i;
\bar d_i^{\mathcal S};
z_i^{\mathrm{ing},\mathcal S};
m_i^{\mathcal S}]
\right).
\end{equation}
By explicitly incorporating modality availability, the shared fusion network
can distinguish observed features from recovered ones and adaptively
integrate appearance, geometric, and ingredient cues under different modality
configurations. This produces a unified food representation for subsequent
nutrition prediction.

\subsection{Progressive Full-to-Partial Modality Learning}

Although the unified fusion module supports different modality configurations, jointly optimizing all configurations from the beginning may make it difficult to learn reliable multimodal representations. We therefore propose Progressive Full-to-Partial Modality Learning, which first establishes a strong representation with full modality inputs and then progressively adapts the model to incomplete modality combinations.
\noindent\textbf{Stage I: Full-Modality Anchor Learning.}
In the first stage, Uni-Nutri is trained exclusively with the complete RGB-Depth-Ingredient configuration. With appearance, geometric, and ingredient information fully observed, the model learns an informative full-modality representation $z_i^{\mathcal{F}}$. This stage provides a stable representation anchor for subsequent missing-modality learning.
\noindent\textbf{Stage II: Partial-Modality Adaptation and Guidance.}
We progressively introduce RGB, RGB-Ingredient, and RGB-Depth configurations by gradually decreasing the sampling probability of the full-modality input. Since different missing patterns lead to distinct representation discrepancies, we employ modality-specific residual adapters to refine partial-modality features:
\begin{equation}
\hat z_i^{\mathcal{S}}
=
\operatorname{LN}
\left(
z_i^{\mathcal{S}}
+
\gamma g_i^{\mathcal{S}}
\odot
A_{\mathcal{S}}(z_i^{\mathcal{S}})
\right).
\end{equation}
Furthermore, the full-modality representation is treated as a stop-gradient anchor to guide partial-modality learning. We minimize the cosine discrepancy between the adapted partial representation and its full-modality counterpart:
\begin{equation}
\mathcal{L}_{\mathrm{align}}
=
1-
\frac{1}{B}
\sum_{i=1}^{B}
\operatorname{cos}
\left(
\hat z_i^{\mathcal{S}},
\operatorname{sg}(z_i^{\mathcal{F}})
\right).
\end{equation}
This asymmetric guidance transfers rich multimodal knowledge from complete observations to partial configurations without allowing incomplete representations to distort the full-modality anchor. In this way, Uni-Nutri improves robustness to modality absence while preserving full-modality predictive capability.


\begin{table*}[t]
\centering
\renewcommand{\arraystretch}{0.85}
\setlength{\tabcolsep}{4pt}
\tiny

\resizebox{1\textwidth}{!}{%
\begin{tabular}{clcccccc}
\toprule
\textbf{Input} & \textbf{Method}
& \textbf{Calories} & \textbf{Mass} & \textbf{Fat}
& \textbf{Carb.} & \textbf{Protein} & \textbf{Mean} \\
\midrule
\multirow{10}{*}{RGB}
& Coarse-to-Fine Nutrition \cite{10246427}
& 24.1 & 19.4 & 36.0 & 32.1 & 33.5 & 29.0 \\
& Google-Nutrition-rgb \cite{thames2021nutrition5k}
& 26.1 & 18.8 & 34.2 & 31.9 & 29.5 & 28.1 \\
& Swin-Nutrition \cite{foods11213429}
& 16.2 & 13.7 & 24.9 & 21.8 & 25.4 & 20.4 \\
& Portion-Nutrition \cite{shao2023end}
& 15.8 & -- & -- & -- & -- & -- \\
& RoDE \cite{jiao2024rode}
& 52.4 & 38.4 & 67.1 & 47.8 & 53.9 & 51.9 \\
& RDINet (RGB-only) \cite{kuang2026rdinet}
& -- & -- & -- & -- & -- & 18.2 \\
& DPF-Nutrition \cite{foods12234293}
& 14.7 & 10.6 & 22.6 & 20.7 & 20.2 & 17.8 \\
& Zhao et al. \cite{zhao2024visual}
& 15.7 & 11.8 & 21.4 & 18.8 & 17.7 & 17.1 \\
& OmniFood8K \cite{yu2026omnifood8k} & 14.1 & \textbf{10.2} & 21.0 & 18.9 & \textbf{18.4} & 16.5 \\
\resultrow & Uni-Nutri\_RGB (\textbf{Ours})
& \textbf{13.4 }& 11.1 & \textbf{19.9} & \textbf{18.5} & 18.7 & \textbf{16.3} \\
\midrule
\multirow{15}{*}{RGB-D}
& CMX \cite{10231003}
& 21.8 & 20.7 & 34.8 & 37.0 & 33.2 & 29.5 \\
& HINet \cite{BI2023109194}
& 24.5 & 25.2 & 43.4 & 39.9 & 38.8 & 34.3 \\
& CDINet \cite{zhang2021cross}
& 21.1 & 20.4 & 37.1 & 37.1 & 32.8 & 29.7 \\
& DEFNet \cite{9889192}
& 32.7 & 34.2 & 48.9 & 40.3 & 43.8 & 39.9 \\
& TriTransNet \cite{liu2021tritransnet}
& 22.1 & 20.1 & 37.5 & 34.8 & 38.0 & 30.5 \\
& Deliver \cite{zhang2023delivering}
& 29.5 & 25.9 & 48.3 & 47.7 & 46.1 & 39.5 \\
& Google-Nutrition-rgbd \cite{thames2021nutrition5k}
& 18.8 & 18.9 & \textbf{18.1} & 23.8 & 20.9 & 20.1 \\
& Domain Adaptation-Nutrition \cite{9874714}
& 16.8 & -- & -- & -- & -- & -- \\
& RGB-D Net \cite{SHAO2023136309}
& 15.0 & 10.8 & 23.5 & 22.4 & 21.0 & 18.5 \\
& ADFE-224 \cite{zhang2025adaptive}
& 14.9 & 11.7 & 23.8 & 21.7 & 21.4 & 18.7 \\
& ADFE-384 \cite{zhang2025adaptive}
& 14.4 & 11.7 & 22.5 & 21.0 & 19.4 & 17.8 \\
& FBFPN \cite{ma2025food}
& 14.0 & 10.3 & 22.6 & 19.5 & 20.2 & 17.3 \\
& Open-Vocabulary Nutrition \cite{parinayok2023open}
& 13.9 & \textbf{8.9} & 21.4 & 22.1 & 19.6 & 17.2 \\
& RDINet \cite{kuang2026rdinet}
& 14.9 & 11.2 & 19.7 & 18.9 & 19.5 & 16.8 \\
\resultrow &  Uni-Nutri\_RGB-D (\textbf{Ours})
& \textbf{13.1} & 10.3 &19.9 & \textbf{18.7} & \textbf{18.6} & \textbf{16.1} \\
\midrule
\resultrow RGB-Ing & Uni-Nutri (\textbf{Ours})
& \textbf{12.9} & \textbf{10.8} & \textbf{18.2} & \textbf{17.4} & \textbf{17.0} &  \textbf{15.2} \\
\midrule
\multirow{4}{*}{RGB-D-Ing}
& IMIR-Net \cite{NIAN2024104664}
& 14.5 & 10.4 & 21.8 & 20.4 & 20.0 & 17.4 \\
& DSDGF-Nutri \cite{hou2025dsdgf}
& 13.0 & \textbf{8.5} & 21.1 & 19.7 & 19.1 & 16.2 \\
& Feng et al. \cite{10774071}
& 13.7 & 9.8 & 19.2 & 19.3 & 17.6 & 15.9 \\
\resultrow & Uni-Nutri\_RGB-DI  \textbf{(Ours)}
& \textbf{12.5} & 9.9 & \textbf{17.7} & \textbf{17.2} & \textbf{16.7} & \textbf{14.8} \\
\bottomrule
\end{tabular}%
}
\captionsetup{skip=3pt}
\caption{PMAE comparison with recent methods on the Nutrition5K dataset.}
\label{tab:nutrition5k_comparison}
\end{table*}

\begin{table}[t]
\centering
\scriptsize
\renewcommand{\arraystretch}{1.05}
\setlength{\tabcolsep}{0.5pt}

\begin{tabular}{@{}llcccccc@{}}
\toprule
Input
& Method
& Calorie
& Mass
& Fat
& Carb.
& Protein
& Mean \\
\midrule

\resultrow RGB & Uni-Nutri (\textbf{Ours})
&\textbf{ 24.79} & \textbf{28.70} & \textbf{44.06} & \textbf{28.34}
& \textbf{36.75} & \textbf{32.53} \\

\midrule

\multirow{10}{*}{RGB-D}
& CPNet (\citeyear{hu2024cross})
& 86.79 & 85.27 & 91.69 & 55.07 & 90.12 & 81.79 \\

& CMX  (\citeyear{10231003})
& 73.35 & 84.73 & 87.07 & 56.17 & 84.29 & 77.12 \\

& AirSOD  (\citeyear{zeng2023airsod})
& 57.86 & 47.88 & 95.35 & 68.80 & 66.25 & 67.23 \\

& LESOD (\citeyear{zhong2025lesod})
& 46.82 & 43.46 & 96.37 & 62.10 & 53.36 & 60.42 \\

& RGB-D Net (\citeyear{SHAO2023136309})
& 42.08 & 43.03 & 78.84 & 49.29 & 66.33 & 55.91 \\

& ADINet (\citeyear{wang2025asymmetric})
& 40.35 & 36.11 & 67.41 & 58.20 & 45.79 & 49.57 \\

& Open-Vocabulary (\citeyear{parinayok2023open})
& 37.76 & 39.53 & 62.71 & 33.48 & 51.29 & 44.95 \\

& PLFRNet (\citeyear{han2025perceptual})
& 31.54 & 36.77 & 53.77 & 32.22 & 42.38 & 39.34 \\

& Depth-Nutrition  (\citeyear{11498448})
& 27.87 & \textbf{26.68} & 44.80 & 30.73
& \textbf{34.28} & 32.87 \\

\resultrow &  Uni-Nutri\_RGB-D \textbf{(Ours)}
& \textbf{24.05} & 29.04 & \textbf{42.59} & \textbf{27.43}
& 35.77 & \textbf{31.78} \\

\midrule
\resultrow RGB-Ing & Uni-Nutri (\textbf{Ours})
& \textbf{ 22.07 }
& \textbf{ 28.04 }
& \textbf{ 30.97 }
& \textbf{ 25.75 }
& \textbf{ 26.46 }
& \textbf{ 26.66} \\

\midrule
\resultrow RGB-D-Ing & Uni-Nutri (\textbf{Ours})
& \textbf{ 22.08 }
& \textbf{ 28.17 }
& \textbf{ 30.63 }
& \textbf{ 24.77 }
& \textbf{ 26.44 }
& \textbf{26.42} \\

\bottomrule
\end{tabular}

\caption{PMAE comparison with recent methods on the MetaFood3D dataset.}
\label{tab:metafood3d_comparison}
\end{table}

\subsection{Loss Design}

We use PMAE as the regression objective and optimize the two training
stages as follows.
During Stage I, Uni-Nutri is trained only with the full-modality configuration $\mathcal{F}$:
\begin{equation}
\mathcal{L}_{\mathrm{I}}
=
\mathcal{L}_{\mathrm{PMAE}}^{\mathcal{F}}.
\end{equation}
During Stage II, the full-modality branch remains the primary anchor, while a partial-modality configuration $\mathcal{S}\subset\mathcal{F}$ is jointly optimized with representation guidance. The overall objective is formulated as:
\begin{equation}
\mathcal{L}_{\mathrm{II}}
=
\mathcal{L}_{\mathrm{PMAE}}^{\mathcal{F}}
+
\lambda_{1}
\mathcal{L}_{\mathrm{PMAE}}^{\mathcal{S}}
+
\lambda_{2}
\mathcal{L}_{\mathrm{align}}
+
\lambda_{3}
\mathcal{L}_{\mathrm{OT}} + \mathcal{L}_{\mathrm{RISC}},
\end{equation}
where $\lambda_1$, $\lambda_2$, and $\lambda_3$ control the partial-modality nutrition supervision, full-to-partial feature alignment, and Depth Proxy OT guidance, respectively. 


\section{Experiments}


\noindent\textbf{Dataset.}
We conduct experiments on three food nutrition estimation datasets: Nutrition5K~\cite{thames2021nutrition5k}, MetaFood3D~\cite{chen2024metafood3d}, and OmniFood8K~\cite{yu2026omnifood8k}. We follow the official training and evaluation splits of each dataset and use a batch size of 8 in all experiments.
OmniFood8K provides RGB images and ingredient annotations but no depth measurements. For this dataset, we therefore disable the depth branch and the OT-guided depth proxy module.
\noindent\textbf{Evaluation Metric.}
We adopt Percentage Mean Absolute Error (PMAE) to evaluate nutrition prediction performance. PMAE measures the absolute prediction error relative to the average ground-truth value. Given $N$ samples, MAE and PMAE are defined as:
\begin{equation}
\begin{aligned}
\mathrm{MAE}
&=
\frac{1}{N}
\sum_{i=1}^{N}
\left|
y_i-\hat{y}_i
\right|,\\
\mathrm{PMAE}
&=
\frac{
\mathrm{MAE}
}{
\frac{1}{N}\sum_{i=1}^{N}y_i
}
\times 100\%,
\end{aligned}
\end{equation}
where $y_i$ and $\hat{y}_i$ denote the ground-truth and predicted values of the $i$-th sample, respectively.


\noindent\textbf{Baselines.}
We compare Uni-Nutri with representative nutrition estimation methods using RGB, RGB and depth (RGB-D), and RGB, depth, and ingredient (RGB-D-Ing) as inputs. 


\noindent\textbf{Implementation Details.}
All experiments were implemented in PyTorch on a single NVIDIA RTX 3090 GPU.
The ConvNeXt-Base visual backbone is initialized with self-supervised pretrained weights from DINOv3 \cite{simeoni2025dinov3}. 
The model was trained for 150 epochs with a batch size of 8. We used AdamW as the optimizer, with initial learning rates of $1\times10^{-5}$ for the visual backbones and $1\times10^{-4}$ for the remaining modules.

\subsection{Main Results}

For a fair comparison, we group existing methods according to their input modality configurations. Unlike prior approaches that train separate models for different configurations, Uni-Nutri supports all RGB-anchored modality combinations within a single model. 
As shown in Tables~\ref{tab:nutrition5k_comparison}, \ref{tab:metafood3d_comparison}, and \ref{tab:omnifood8k_comparison}, Uni-Nutri achieves mean PMAE values of 16.3, 16.1, 15.2, and 14.8 for RGB, RGB-D, RGB-I, and RGB-D-I on Nutrition5K, respectively, outperforming the strongest comparable baselines across all four settings. The performance generally improves as depth and ingredient information become available, with the RGB-D-I configuration achieving the best result. 
On MetaFood3D, incorporating depth and ingredient information reduces PMAE from 32.53 with RGB to 26.42 with RGB-D-I, demonstrating the benefit of geometric and semantic cues.
Since OmniFood8K does not provide depth information, we evaluate Uni-Nutri under the RGB and RGB-I configurations, obtaining mean PMAE values of 7.4 and 7.0, respectively. 
Overall, Uni-Nutri consistently handles varying modality configurations within a single unified model while achieving state-of-the-art or highly competitive performance across all three benchmark datasets.

\begin{table}[t]
\centering
\scriptsize
\renewcommand{\arraystretch}{0.9}
\setlength{\tabcolsep}{1pt}

\resizebox{\columnwidth}{!}{
\begin{tabular}{@{}llcccccc@{}}
\toprule
Input
& Method
& Calorie
& Mass
& Fat
& Carb.
& Protein
& Mean \\
\midrule

\multirow{12}{*}{RGB}
& Inception V3 
& 17.2 & 10.0 & 17.8 & 13.8 & 20.5 & 16.0 \\

& ResNet-50 
& 10.2 & 5.1 & 11.0 & 11.1 & 14.8 & 10.4 \\

& ResNet-101
& 10.9 & 6.0 & 12.2 & 9.1 & 15.2 & 10.6 \\

& DenseNet-121 
& 12.1 & 7.4 & 13.7 & 10.5 & 18.2 & 12.4 \\

& DenseNet-161 
& 12.2 & 7.6 & 12.7 & 12.6 & 16.3 & 12.3 \\

& EfficientNet 
& 27.1 & 10.4 & 28.3 & 38.9 & 40.0 & 28.9 \\

& MobileNetV3 
& 17.1 & 8.5 & 18.5 & 21.2 & 27.1 & 18.5 \\

& Swin Transformer 
& 27.7 & 15.1 & 29.6 & 42.6 & 41.0 & 31.2 \\

& ConvNeXt 
& 10.1 & 5.6 & 10.8 & 9.5 & 13.3 & 9.8 \\

& ConvNeXt V2 
& 15.5 & 6.4 & 11.3 & 9.3 & 12.6 & 11.2 \\

& OmniFood8K
& 8.8 & \textbf{4.5} & 9.5 & 8.0 & 12.6 & 8.6 \\ 

\resultrow &  Uni-Nutri\_RGB \textbf{(Ours)}
& \textbf{7.3} & \textbf{4.5} & \textbf{8.1} & \textbf{7.6} & \textbf{9.7} & \textbf{7.4} \\

\midrule

\resultrow RGB-I & Uni-Nutri (\textbf{Ours})
& \textbf{7.0} & \textbf{4.4} & \textbf{7.7} & \textbf{7.2} & \textbf{9.1} & \textbf{7.0} \\

\bottomrule
\end{tabular}
}

\caption{PMAE comparison with different baselines on the OmniFood8K dataset.}
\label{tab:omnifood8k_comparison}
\end{table}

\begin{figure}[]
    \centerline{\includegraphics[width=0.95\linewidth]{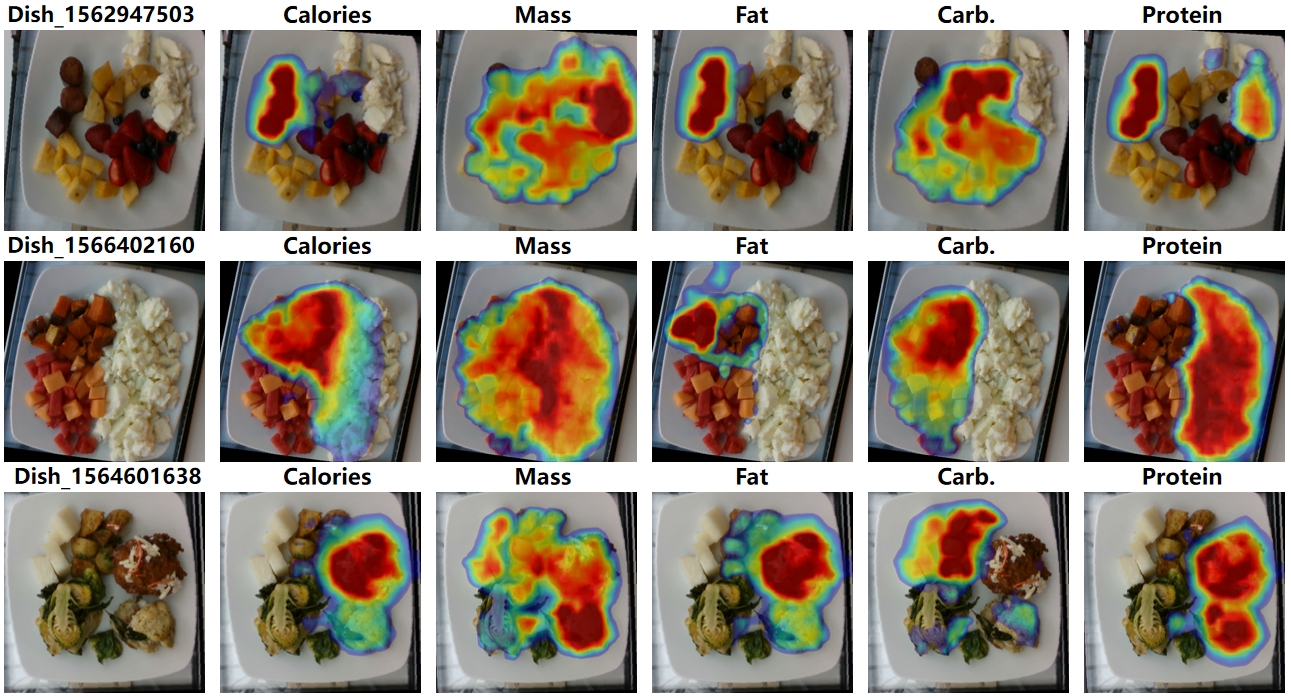}}
    \caption{Grad-CAM visualization of task-specific attention across different nutritional attributes.}
\captionsetup{skip=3pt}
    \label{image_heathot}
\end{figure}

\noindent\textbf{Qualitative Visualization. }
Fig.~\ref{image_heathot} presents the Grad-CAM visualizations of our method for different nutritional attributes. Uni-Nutri focuses on food regions, while the distinct activation patterns indicate nutrient-specific visual cues.

\begin{table}[t]
\centering
\scriptsize
\setlength{\tabcolsep}{1.6pt}
\renewcommand{\arraystretch}{1}

\resizebox{\columnwidth}{!}{
\begin{tabular}{lcccccccccc}
\toprule
\multirow{2}{*}{Baseline}
& \multicolumn{3}{c}{Complementarity-aware Fusion}
& \multirow{2}{*}{PFTP}
& \multirow{2}{*}{\shortstack{Trainable\\Params (M)}}
& \multicolumn{5}{c}{PMAE (\%)} \\
\cmidrule(lr){2-4}
\cmidrule(lr){7-11}

& VGIR
& OTDP
& RISC
&
&
& RGB
& RGB-D
& RGB-I
& RGB-D-I
& Avg. \\
\midrule

\checkmark
&
&
&
&
& 175.12
& 18.3
& 18.2
& 18.0
& 17.9
& 18.1 \\

\checkmark
& \checkmark
&
&
&
& 184.86
& 16.9
& 16.9
& 16.7
& 16.7
& 16.8 \\

\checkmark
& \checkmark
& \checkmark
&
&
& 191.19
& 16.7
& 16.7
& 16.4
& 16.4
& 16.6 \\

\checkmark
& \checkmark
& \checkmark
& \checkmark
&
& 193.83
& 16.6
& 16.6
& 16.2
& 16.2
& 16.4 \\

\checkmark
& \checkmark
& \checkmark
& \checkmark
& \checkmark
& 193.83
& \textbf{16.3}
& \textbf{16.1}
& \textbf{15.2}
& \textbf{14.8}
& \textbf{15.6} \\

\bottomrule
\end{tabular}
}


\caption{Ablation study of the main components of Uni-Nutri on Nutrition5K.}
\label{tab:ablation}
\end{table}







\begin{table}[t]
\centering

\scriptsize
\setlength{\tabcolsep}{1.8pt}
\renewcommand{\arraystretch}{0.95}

\resizebox{\columnwidth}{!}{
\begin{tabular}{llcccccc}
\toprule
\multirow{2}{*}{Method}
& \multirow{2}{*}{Metric}
& \multicolumn{4}{c}{Input Configuration}
& \multirow{2}{*}{\shortstack{Models /\\Training Runs}}
& \multirow{2}{*}{\shortstack{Aggregate\\Params (M)}} \\
\cmidrule(lr){3-6}
&
& RGB
& RGB-D
& RGB-I
& RGB-D-I
&
& \\
\midrule

\multirow{2}{*}{Swin}
& Params (M)
& 88.46
& 175.34
& 88.72
& 175.60
& \multirow{2}{*}{4 / 4}
& \multirow{2}{*}{528.13} \\

& PMAE (\%)
& 21.1
& 18.3
& 17.6
& 17.3
& 
&  \\

\midrule

\multirow{2}{*}{Swin + Uni-Nutri}
& Params (M)
& \multicolumn{4}{c}{\textbf{192.46 (shared)}}
& \multirow{2}{*}{\textbf{1 / 1}}
&  \multirow{2}{*}{\textbf{192.46}} \\
& PMAE (\%)
& \textbf{18.0}
& \textbf{17.7}
& \textbf{16.1}
& \textbf{15.5}
& 
& \\

\bottomrule
\end{tabular}}

\caption{Comparison of separate and unified Swin-based models on Nutrition5K.}
\label{tab:swin_effectiveness}
\end{table}

\subsection{Ablation Study}
\noindent\textbf{Component Analysis.}
We construct a ConvNeXt-based baseline by uniformly sampling the four RGB-anchored modality configurations during training. We then progressively introduce VGIR, OTDP, RISC, and PFTP to evaluate their individual contributions. As shown in Table~\ref{tab:ablation}, each component consistently improves the overall performance, and their combination achieves the best results across all modality configurations. 
We additionally report the cumulative number of trainable parameters. The proposed modules introduce modest parameter overhead, while PFTP improves performance without adding trainable parameters.

\noindent\textbf{Backbone Adaptability.}
To evaluate the generalizability of Uni-Nutri across visual backbones, we conduct a controlled comparison using the Swin Transformer. The baseline trains four separate models for different modality configurations, whereas Uni-Nutri supports all configurations with a single jointly trained model. Uni-Nutri consistently achieves lower PMAE while reducing the number of models and training runs from four to one, and the aggregate trainable parameters from 528.13M to 192.46M.

\section{Conclusion}

In this work, we presented Uni-Nutri, a unified RGB-anchored framework that supports four practical modality configurations within a single model. Complementarity-Aware Multimodal Fusion distinguishes observed and missing inputs and integrates appearance, geometric, and ingredient cues according to their availability. For observed ingredients, VGIR identifies visually consistent semantic evidence. 
OTDP learns depth proxies using depth features as training targets, while RISC retrieves and weights prototypes when ingredient labels are unavailable.
PFTP further transfers knowledge from complete observations to partial configurations, improving robustness while preserving full-modality performance. 
Experiments on three datasets show Uni-Nutri achieves lower mean PMAE than SOTA baselines.




\bibliography{aaai2027}




\twocolumn[{%
  \centering
{\huge\bfseries Supplementary Material for Uni-Nutri\par}
  \vspace{3em}
}]



\begin{figure}[t]
    \centering
   \includegraphics[width=\columnwidth]{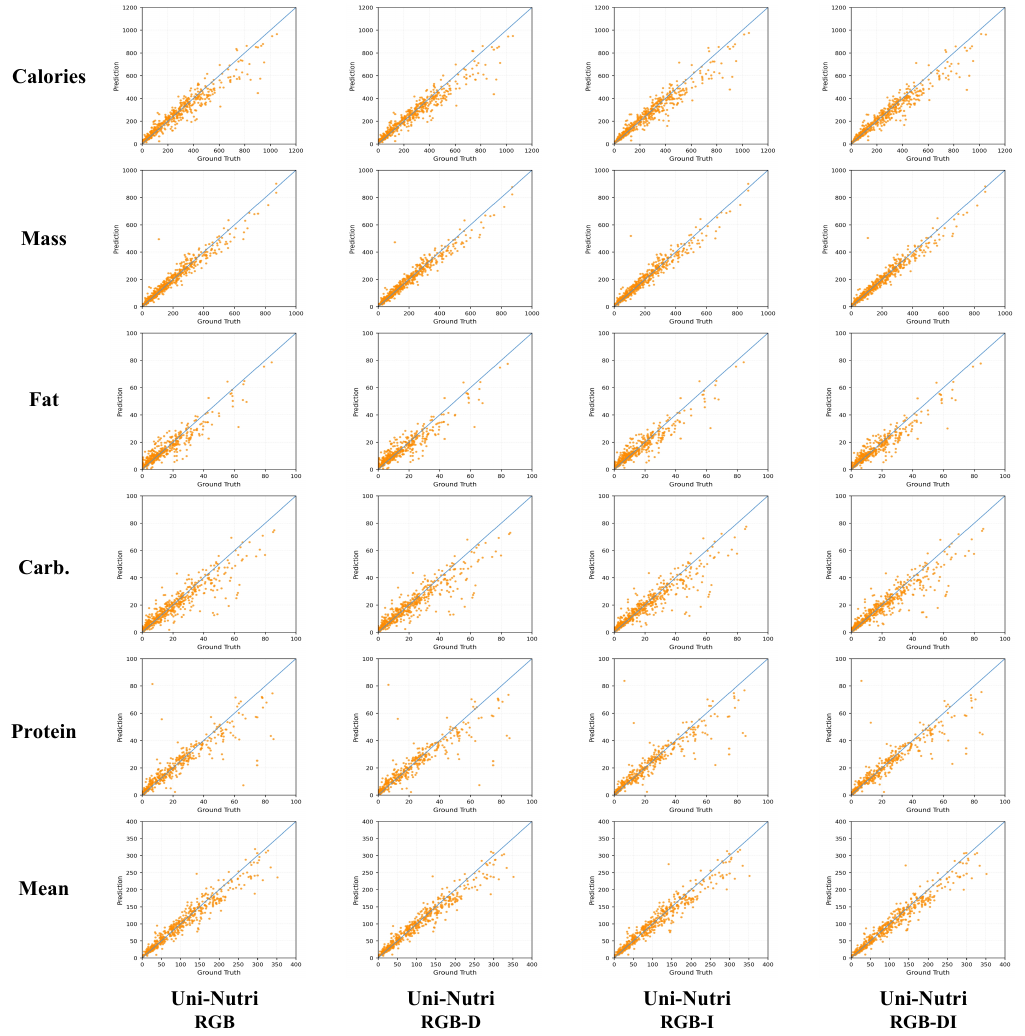}
        \caption{Scatter plots of predicted versus
        ground-truth nutritional values under the four supported
        modality configurations. The diagonal line indicates ideal
        predictions.}

    \label{fig:scatter_vis}
\end{figure}

\section{Visualization Analysis}
\label{app:visualization}

To complement the quantitative comparison based on PMAE, we further present prediction--ground-truth scatter plots for the four supported input configurations: RGB, RGB-D, RGB-I, and RGB-DI, as shown in Fig.~\ref{fig:scatter_vis}. 
For each configuration, the first five rows visualize the predictions of calories, mass, fat, carbohydrate, and protein, respectively, while the final row presents the mean of the normalized ground-truth and predicted values across the five nutritional targets. 
The diagonal line denotes the ideal prediction condition, where the predicted value exactly matches the ground truth. 
Overall, most samples are distributed close to the diagonal, demonstrating that Uni-Nutri produces predictions that are generally consistent with the corresponding ground-truth values. 
Compared with the RGB-only configuration, incorporating depth or ingredient information generally leads to a tighter concentration around the diagonal, while the complete RGB-D-I configuration exhibits the most consistent prediction pattern. 
This observation is consistent with the expectation that additional complementary modalities provide richer geometric and compositional cues for nutrition estimation.

\begin{table*}[t]
\centering
\caption{Analysis of all possible modality availability configurations.
$R$, $D$, and $I$ denote RGB, depth, and ingredient information,
respectively.}
\label{tab:modality_config_analysis}

\scriptsize
\setlength{\tabcolsep}{15pt}
\renewcommand{\arraystretch}{1}

\begin{tabular}{@{}ccc c c p{7.0cm}@{}}
\toprule
\multicolumn{3}{c}{\textbf{Available Modalities}}
& \multirow{2}{*}{\textbf{Configuration}}
& \multirow{2}{*}{\textbf{Included}}
& \multirow{2}{*}{\textbf{Rationale}} \\
\cmidrule(lr){1-3}
\textbf{RGB}
& \textbf{Depth}
& \textbf{Ingredient}
& & & \\
\midrule

$\times$
& $\times$
& $\times$
& None
& $\times$
& No food observation is available; therefore, sample-specific
nutrition estimation is undefined. \\

\checkmark
& $\times$
& $\times$
& RGB
& \checkmark
& Provides appearance, semantic, and spatial evidence and constitutes
the basic setting for image-based nutrition estimation. \\

$\times$
& \checkmark
& $\times$
& Depth
& $\times$
& Provides geometric and portion-related cues but lacks sufficient
appearance and semantic evidence for reliable food recognition. \\

$\times$
& $\times$
& \checkmark
& Ingredient
& $\times$
& Provides composition semantics, but ingredient names alone do not
specify the quantities or portion sizes required for nutrition
estimation. \\

\checkmark
& \checkmark
& $\times$
& RGB-D
& \checkmark
& Combines appearance and semantic evidence with complementary
geometric and portion-related cues. \\

\checkmark
& $\times$
& \checkmark
& RGB-I
& \checkmark
& Complements visual observations with explicit ingredient-level
composition semantics. \\

$\times$
& \checkmark
& \checkmark
& Depth-I
& $\times$
& Lacks an RGB appearance anchor for associating geometric and
ingredient information with specific food regions. \\

\checkmark
& \checkmark
& \checkmark
& RGB-D-I
& \checkmark
& Integrates complementary appearance, geometric, and composition
information and serves as the full-modality setting. \\

\bottomrule
\end{tabular}
\end{table*}

\begin{figure}[t]
    \centering
    \includegraphics[width=\columnwidth]{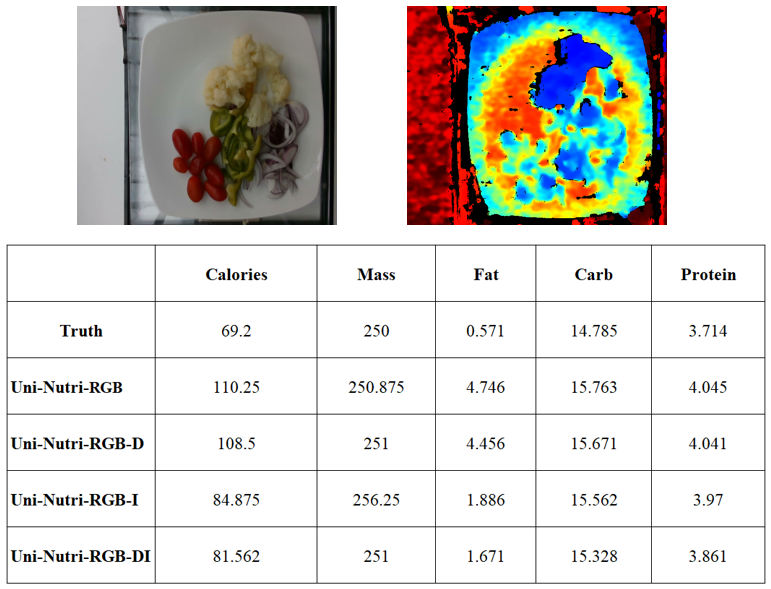}
\caption{Qualitative example under different modality configurations. Compared with RGB-only input, either Depth or Ingredient generally improves the predictions, while RGB-D-I produces the closest overall results.
}
    \label{fig:case_460}
\end{figure}

\subsection{Qualitative Example with Different Modality Availability}

Fig.~\ref{fig:case_460} shows a representative qualitative example under different modality configurations. The top row presents the input RGB image and its corresponding depth map, while the bottom table compares the ground-truth nutrition values with the predictions of Uni-Nutri under RGB, RGB-D, RGB-I, and RGB-D-I settings. 
Compared with the RGB-only setting, incorporating either Depth or Ingredient information generally improves the predictions, while the complete RGB-D-I configuration produces the closest overall results.
This example demonstrates the complementary benefits of depth and ingredient information for improving nutrition estimation.

\section{Analysis of Modality Configurations}
\label{app:modality_configurations}

Given three modalities, namely RGB ($R$), Depth ($D$), and Ingredient
($I$), there are theoretically $2^3=8$ modality availability patterns,
including the empty-input case. However, not all combinations constitute
well-defined or practically meaningful settings for image-based food
nutrition estimation. Uni-Nutri therefore treats RGB as the anchor
modality and supports all four RGB-anchored configurations: RGB,
RGB-D, RGB-I, and RGB-D-I.

Table~\ref{tab:modality_config_analysis} summarizes the information
provided by each possible modality combination and explains whether it
is considered in this work. RGB provides the appearance, semantic, and
spatial evidence required to identify food content and associate the
available geometric or ingredient information with the observed meal.
Depth mainly provides geometric and portion-related cues but is
insufficient for recognizing food content independently. Ingredient
information provides composition semantics, but ingredient names alone
do not specify their quantities or spatial correspondence to the
observed food. Consequently, modality combinations without RGB are not
considered independent input configurations in Uni-Nutri.
Accordingly, Uni-Nutri is designed to handle:
\[
\mathcal{S}
=
\big\{
\{R\},
\{R,D\},
\{R,I\},
\{R,D,I\}
\big\},
\]
covering all practically relevant modality combinations in which RGB
is available. This formulation preserves a consistent visual reference
while allowing Depth and Ingredient information to be flexibly present
or absent.

\begin{table*}[h]
    \centering
    \small
    \caption{MAE comparison with existing methods on the Nutrition5K dataset.}
    \label{table_mae_comparison}
    \renewcommand{\arraystretch}{1.4}
    \setlength{\tabcolsep}{9pt}

    \begin{tabular}{@{}llcccccc@{}}
        \toprule
        \textbf{Input} 
        & \textbf{Method} 
        & \textbf{Calories} 
        & \textbf{Mass} 
        & \textbf{Fat} 
        & \textbf{Carb.} 
        & \textbf{Protein} 
        & \textbf{Mean} \\ 
        \midrule
        
        \multirow{6}{*}{RGB images}
        & Portion-Nutrition \cite{shao2023end} 
        & 40.0 & -- & -- & -- & -- & -- \\

        & Google-Nutrition-rgb \cite{thames2021nutrition5k} 
        & 70.6 & 40.4 & 5.0 & 6.1 & 5.5 & 25.5 \\

        & Coarse-to-Fine Nutrition \cite{10246427} 
        & 61.7 & 38.5 & 4.6 & 6.3 & 5.9 & 23.4 \\

        & Swin-Nutrition \cite{foods11213429} 
        & 41.5 & 27.5 & 3.2 & 4.3 & 4.5 & 16.2 \\

        & DPF-Nutrition \cite{foods12234293} 
        & 37.9 & \textbf{21.2} & 2.9 & 4.1 & 3.6 & 13.9 \\

        \resultrow & \textbf{Uni-Nutri-RGB (Ours)}
        & \textbf{34.6} & 22.2 & \textbf{2.6 }&\textbf{ 3.7} &\textbf{ 3.3 }& \textbf{13.2} \\
        
        \midrule
        
        \multirow{3}{*}{RGB-D images}
        & Google-Nutrition-rgbd \cite{thames2021nutrition5k}
        & 47.6 & 40.7 & 2.3 & 4.6 & 3.7 & 19.7 \\

        & RGB-D Net \cite{SHAO2023136309}
        & 38.5 & 21.6 & 3.0 & 4.4 & 3.7 & 14.2 \\

        \resultrow &  \textbf{Uni-Nutri-RGB-D (Ours)}
        & \textbf{33.7} & \textbf{20.7} & \textbf{2.6} & \textbf{3.7} & \textbf{3.2 }& \textbf{ 12.8} \\
        
        \midrule

	\resultrow RGB + Ingredient & \textbf{Uni-Nutri (Ours)}
         & \textbf{33.2} & \textbf{21.7} & \textbf{2.3} & \textbf{3.5} & \textbf{3.0} & \textbf{12.7} \\

        \midrule

\resultrow RGB-D + Ingredient & \textbf{Uni-Nutri (Ours)}
        &\textbf{32.2} & \textbf{19.9} & \textbf{2.2} & \textbf{3.4} & \textbf{2.9} & \textbf{12.1} \\

        \bottomrule
    \end{tabular}
    
\end{table*}

\section{Additional Experiments}

\subsection{Additional MAE Comparison}
\label{app:mae_comparison}

In addition to PMAE, we report Mean Absolute Error (MAE)
to provide an absolute-error comparison on Nutrition5K.
Table~\ref{table_mae_comparison} summarizes the MAE results of
representative existing methods and Uni-Nutri under different modality
configurations. Lower values indicate better prediction accuracy.

As shown in Table~\ref{table_mae_comparison}, Uni-Nutri achieves
state-of-the-art absolute prediction accuracy on Nutrition5K.
The incorporation of Depth provides additional geometric and
portion-related cues, while Ingredient information offers complementary
composition semantics. The complete RGB-D-Ingredient configuration
achieves the lowest overall prediction error, demonstrating the benefit
of jointly exploiting appearance, geometric, and ingredient information.

\subsection{Backbone Adaptability}
\label{app:backbone_adaptability}

To examine whether the effectiveness of Uni-Nutri depends on the
DINOv3-based ConvNeXt backbone adopted in the main experiments, we
further instantiate the proposed framework using Swin Transformer \cite{liu2021swin}.
Although this controlled comparison is briefly discussed in the main
paper, we provide a more complete breakdown of the parameter counts,
prediction performance, and training cost here for clarity.

Specifically, we compare four separately trained Swin-based models with
a unified Swin-based Uni-Nutri model on Nutrition5K. All compared models
use the same dataset split, Swin backbone configuration, training
settings, and evaluation protocol. Therefore, the main difference is
whether the four input configurations are handled by independently
trained configuration-specific models or jointly supported within a
single unified model.

\begin{table}[t]
\centering
\caption{Comparison of separate and unified Swin-based models on Nutrition5K.}
\label{tab:swin_effectiveness_appendix}

\setlength{\tabcolsep}{1pt}
\renewcommand{\arraystretch}{1.4}

\resizebox{\columnwidth}{!}{
\begin{tabular}{llcccccc}
\toprule
\multirow{2}{*}{Method}
& \multirow{2}{*}{Metric}
& \multicolumn{4}{c}{Input Configuration}
& \multirow{2}{*}{\shortstack{Models /\\Training Runs}}
& \multirow{2}{*}{\shortstack{Aggregate\\Params (M)}} \\
\cmidrule(lr){3-6}
&
& RGB
& RGB-D
& RGB-I
& RGB-D-I
&
& \\
\midrule

\multirow{2}{*}{Swin}
& Params (M)
& 88.46
& 175.34
& 88.72
& 175.60
& \multirow{2}{*}{4 / 4}
& \multirow{2}{*}{528.13} \\

& PMAE (\%)
& 21.1
& 18.3
& 17.6
& 17.3
&
& \\

\midrule

\multirow{2}{*}{Swin+Uni-Nutri}
& Params (M)
& \multicolumn{4}{c}{\textbf{192.46 (shared)}}
& \multirow{2}{*}{\textbf{1 / 1}}
& \multirow{2}{*}{\textbf{192.46}} \\

& PMAE (\%)
& \textbf{18.0}
& \textbf{17.7}
& \textbf{16.1}
& \textbf{15.5}
&
& \\

\bottomrule
\end{tabular}}
\end{table}

As shown in Table~\ref{tab:swin_effectiveness_appendix}, the four
configuration-specific Swin models require four independent training
runs and an aggregate parameter count of 528.13M. In contrast,
Swin + Uni-Nutri supports all four input configurations using a single
jointly trained model with 192.46M shared parameters. This substantially
reduces the overall model storage and training requirements without
maintaining separate networks for different modality configurations.

In terms of prediction performance, Swin + Uni-Nutri consistently
outperforms the corresponding configuration-specific Swin models. The
PMAE is reduced from 21.1 to 18.0 for RGB, from 18.3 to 17.7
for RGB-D, from 17.6 to 16.1 for RGB-I, and from 17.3 to 15.5
for RGB-D-I. These results indicate that jointly learning across
different modality configurations enables effective knowledge sharing
rather than causing interference between them.

Overall, the results demonstrate that the effectiveness of Uni-Nutri
is not restricted to the DINOv3-based ConvNeXt backbone. The proposed
framework can also be applied to Swin Transformer, while replacing
multiple configuration-specific models and training runs with a single
unified model and achieving consistently better performance across all
supported input configurations.

\subsection{Model Complexity and Efficiency}
\label{app:model_complexity}

We further compare the model complexity, inference efficiency, and
nutrition estimation performance of Uni-Nutri with representative
multimodal methods. The number of parameters, FLOPs, inference speed,
and mean PMAE are reported in Table~\ref{tab:model_complexity11}. For
methods whose inference speed is unavailable, we denote the
corresponding result by ``--''.

\begin{table}[]
\centering
\caption{Comparison of model efficiency and performance with
representative methods.}
\label{tab:model_complexity11}
\setlength{\tabcolsep}{0.5pt}
\renewcommand{\arraystretch}{1.5}

\resizebox{\columnwidth}{!}{
\begin{tabular}{lcccc}
\toprule
Method
& Params (M) 
& FLOPs (G) 
& FPS 
& PMAE (\%)  \\
\midrule

RGB-D Net \cite{SHAO2023136309}
& 110.87
& 68.96
& 15.20
& 18.5 \\

CMX \cite{10231003}
& 241.65
& 59.46
& --
& 29.5 \\

HINet \cite{BI2023109194}
& 99.32
& 42.90
& --
& 34.3 \\

CDINet \cite{zhang2021cross}
& 54.81
& 221.20
& --
& 29.7 \\

DEFNet \cite{9889192}
& 45.09
& 227.19
& --
& 39.9 \\

TriTransNet \cite{liu2021tritransnet}
& 137.18
& 257.76
& --
& 30.5 \\

Deliver \cite{zhang2023delivering}
& 59.85
& 23.11
& --
& 39.5 \\

Feng \textit{et al.} \cite{10774071}
& 160.26
& 114.78
& 3.99
& 15.9 \\

\midrule

\textbf{Uni-Nutri (Swin)}
& 192.46 (backbone 173.75)
& 188.98
& 23.38
& 15.5 \\

\textbf{Uni-Nutri (ConvNeXt)}
& 193.83  (backbone 175.12)
& 333.32
& 30.71
& 14.8 \\

\bottomrule
\end{tabular}
}
\end{table}

As shown in Table~\ref{tab:model_complexity11}, Uni-Nutri is not the
smallest model in terms of parameter count or FLOPs, since it maintains
the modality-specific representations and completion components
required to support multiple input configurations within a unified
architecture. Nevertheless, both backbone variants achieve competitive
inference speeds and substantially lower PMAE than most compared
methods.

The Swin-based variant provides a favorable trade-off between
computational cost and prediction accuracy, achieving a mean PMAE of
15.5 at 23.38 FPS. The ConvNeXt-based variant further reduces the
mean PMAE to 14.8 and achieves the highest measured inference speed
of 30.71 FPS, although it requires more FLOPs. This difference also
indicates that theoretical FLOPs do not fully reflect practical
inference speed, which is additionally affected by network structure
and operator execution efficiency.

It is also worth noting that the full-to-partial representation
alignment and OT guidance are used only during training. Therefore,
they do not introduce additional alignment or optimal-transport
computation during inference. Overall, Uni-Nutri achieves a favorable
balance between prediction performance and practical efficiency while
supporting RGB, RGB-D, RGB-I, and RGB-D-I inputs within a single
unified model.

\section{Evaluation of Missing-Modality Recovery}

Our ablation study shows that OTDP and RISC both reduce nutrition estimation error. To examine what each module recovers, we use depth reconstruction to test whether OTDP proxies retain meal-specific geometric information and ingredient retrieval to assess how well the prototypes retrieved by RISC match the annotated ingredients.

\subsection{Depth Reconstruction from OTDP Proxies}

We train a decoder to reconstruct depth maps from OTDP proxy features
on the training set. On the test set, we compare the reconstructed maps
with the measured depth maps using absolute relative error (AbsRel)
and root mean squared error (RMSE).
As shown in Table~\ref{tab:otdp_reconstruction}, OTDP achieves an
AbsRel of 2.409\% and an RMSE of 11.99\,mm. Replacing the proxy with
one from a different meal increases RMSE to 16.07\,mm, while using a
fixed mean depth map yields 14.04\,mm. These results indicate that the
proxies retain geometric information specific to the input meal.

\begin{table}[]
\centering
\small
\begin{tabular}{@{}lrr@{}}
\toprule
Method & AbsRel (\%) $\downarrow$ & RMSE (mm) $\downarrow$ \\
\midrule
Mismatched proxy     & 3.452 & 16.07 \\
Fixed mean depth map & 3.098 & 14.04 \\
Zero proxy           & 3.061 & 14.48 \\
All-ones proxy       & 3.093 & 14.63 \\
Random proxy         & 3.094 & 14.60 \\
OTDP                 & \textbf{2.409} & \textbf{11.99} \\
\bottomrule
\end{tabular}
\caption{Depth reconstruction error for OTDP and five controls.}
\label{tab:otdp_reconstruction}
\end{table}

\begin{table}[]
\centering
\small
\begin{tabular}{@{}lrr@{}}
\toprule
Input & Top-1 hit rate (\%) & Top-5 hit rate (\%) \\
\midrule
RGB   & 25 & 39 \\
RGB-D & 30 & 40 \\
\bottomrule
\end{tabular}
\caption{Ingredient retrieval hit rates when the ingredient list
is withheld at inference.}
\label{tab:risc_retrieval}
\end{table}

\subsection{Ingredient Retrieval with RISC}

\begin{figure}[]
    \centering
    \includegraphics[width=\columnwidth]{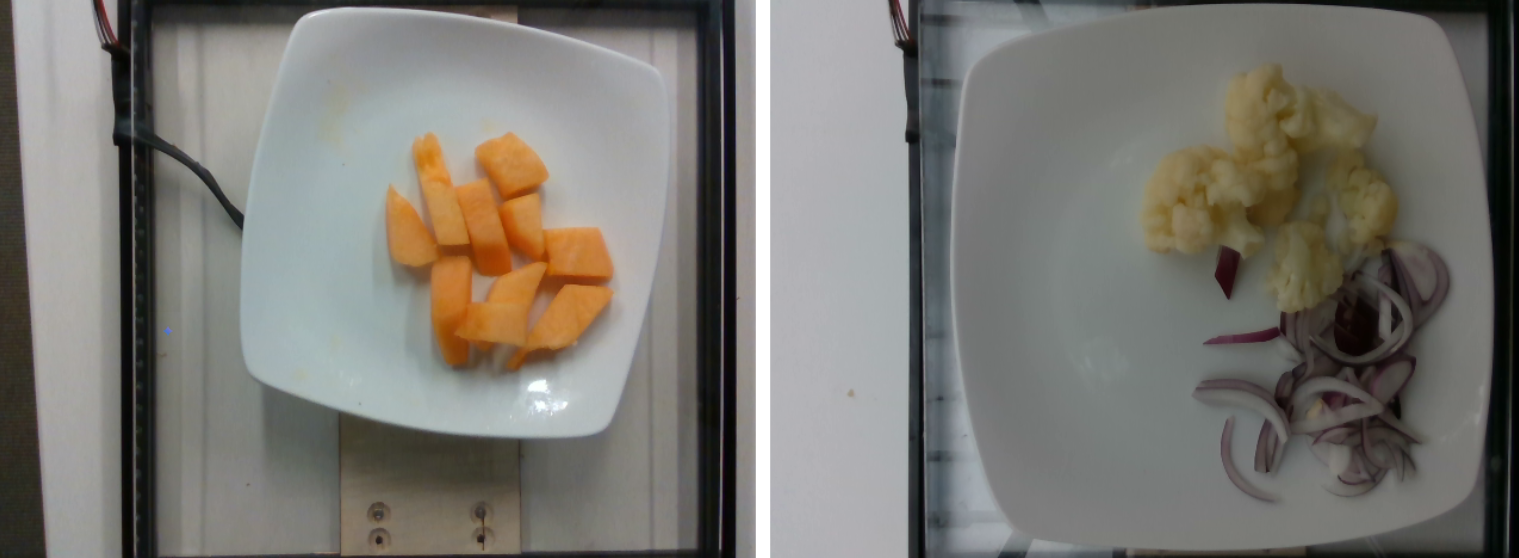}
 \caption{Examples of ingredient retrieval with RISC.
    Left: RISC retrieves cantaloupe-related prototypes, matching the
    sole annotated ingredient. Right: cauliflower-related prototypes
    receive 79.45\% of the total retrieval weight, but RISC misses
    the onions. Images from Nutrition5k~\cite{thames2021nutrition5k}}
    \label{fig:risc_retrieval_examples}
\end{figure}

When the ingredient list is unavailable, we map the prototypes retrieved
by RISC to approximate ingredient names and compare them with the
annotations for each test meal. We count a top-$k$ hit if at least one
of the first $k$ retrieved names matches an annotated ingredient.
As shown in Table~\ref{tab:risc_retrieval}, adding depth increases the
top-1 hit rate from 25\% to 30\%, while the top-5 hit rate increases
from 39\% to 40\%. 
Figure~\ref{fig:risc_retrieval_examples} shows two examples of
ingredient retrieval. In the left panel (\texttt{dish\_1558639818}),
RISC retrieves cantaloupe-related prototypes, matching the only
annotated ingredient. In the right panel (\texttt{dish\_1565035746}),
cauliflower-related prototypes account for 79.45\% of the total
retrieval weight, but RISC misses the annotated onions. The right
panel illustrates how a top-$k$ hit can reflect only partial
ingredient coverage.

\label{app:implementation}



\end{document}